\documentclass[twocolumn,10pt]{asme2e}
\usepackage{amsmath}
\usepackage{graphicx} 
\usepackage{amssymb}
\usepackage{stfloats}
\usepackage{capt-of}
\usepackage{url}
\usepackage{xcolor}

\confshortname{DMD2027\\[5pt]}
\conffullname{the 2027 Design of Medical Devices Conference\\[3pt]}

\confdate{March 29-31}
\confyear{2027}
\confcity{Minneapolis, MN}
\confcountry{USA}

\papernum{DMD2027-10XX}

\title{Multimodal Visual Interaction for an Assistive Pan--Tilt Shower Control}

\author{%
    Zhiyu Ren$^{1}$,\hspace{1em}
    Jianyu Zhang$^{2}$,\hspace{1em}
    Girish Krishnan$^{1,2}$%
    \thanks{Address all correspondence to this author.
    Email: gkrishna@illinois.edu.}
    \affiliation{%
        $^{1}$Department of Industrial and Systems Engineering,
        University of Illinois Urbana-Champaign,
        Urbana, Illinois, 61801\\[6pt]
        $^{2}$Department of Mechanical Sciences and Engineering,
        University of Illinois Urbana-Champaign,
        Urbana, Illinois, 61801\\[6pt]
    }
}

\begin{document}

\maketitle    

\begin{abstract}
\it Independent showering is an important personal-care activity, yet positioning a showerhead can be difficult for older adults and individuals with limited strength or mobility. This paper presents a vision-based assistive shower prototype that integrates continuous gesture control and concurrent facial expression monitoring in a single controller for a motorized two-axis pan--tilt mechanism. Palm displacement sets the target yaw and pitch, while a ResNet18 classifier maps facial expressions to \texttt{STOP} or \texttt{CONTINUE} requests. A \texttt{STOP} request overrides the gesture-derived target and commands a preset side-facing orientation intended to direct the spray away from the user. In 30 gesture-control trials, the kinematic model predicted the displacement of a marker attached to the showerhead with a mean absolute error of 10.24 mm and a root-mean-square error of 12.65 mm relative to depth-camera measurements. In offline testing on 154 frontal images from 11 held-out subjects in the Karolinska Directed Emotional Faces dataset, the classifier achieved 94.16\% accuracy across seven expression classes and produced the expected request for all 154 images under the predefined mapping. The median image-to-request latency was 6.88~ms on an Apple M4 chip.
\end{abstract}


\section{INTRODUCTION}

Population aging is increasing the need for assistive technologies that support independence in activities of daily living (ADLs). The World Health Organization projects that the global population aged 60 years and older will reach 2.1 billion by 2050~\cite{who_ageing}. Showering presents particular challenges for older adults and individuals with mobility impairments because it requires coordinated reaching, grasping, and positioning movements~\cite{murphy2007bath,naik2004bathing}. Interviews with older adults with mobility disabilities have identified difficulties with lifting the arms, reaching different body regions, and handling showerheads~\cite{bhowmick2026showering}. These difficulties can make independent showering demanding even when the user remains capable of performing other personal-care tasks.

A showerhead support can reduce the effort of holding the device, but a seated user may still need to reach for it to redirect the spray. ShowerFlex, a passive support developed in prior work, holds the showerhead in place after manual repositioning~\cite{ren2026showerflex}. The I-Support bathing robot uses discrete voice and gesture commands to select, pause, and stop predefined washing tasks~\cite{zlatintsi2020isupport}. For continuous showerhead aiming, the interface must translate hand movement into changes in spray direction while allowing the user to pause and explicitly resume adjustment.

In this work, we develop a vision-based control system for a motorized pan--tilt showerhead using hand tracking and facial expression monitoring. Palm displacement is mapped to yaw and pitch commands for a motorized two-axis pan--tilt mechanism, with a deadzone and command smoothing to reduce tracking fluctuations. Meanwhile, a ResNet18 classifier continuously monitors facial expressions. When an expression mapped to \texttt{STOP} is detected, the controller overrides gesture commands and rotates the showerhead toward a preset side-facing orientation to redirect the spray away from the user. Gesture control resumes only after an explicit open-palm gesture.

The gesture-control experiment evaluated the physical pan--tilt mechanism across 30 commands by comparing model-predicted displacement magnitudes of a marker attached to the showerhead with depth-camera measurements. An offline evaluation on 154 frontal images from 11 held-out subjects assessed seven-class facial expression recognition accuracy, agreement with the predefined \texttt{STOP}/\texttt{CONTINUE} mapping, and image-to-request latency.
\section{RELATED WORK}

Robot-assisted bathing has addressed the sensing and contact requirements of robotic washing. Erickson et al.~\cite{erickson2019capacitive} used capacitive sensing to track the body during assisted dressing and bathing. RABBIT~\cite{madan2024rabbit} combined visual and thermal perception with compliant contact for bed bathing, while VTTB~\cite{gu2024vttb} used visual and tactile feedback to guide cleaning along body contours. These studies focus on robot-controlled washing and physical interaction with the body. In contrast, the present system uses hand movements to specify the showerhead orientation directly.

The I-Support bathing robot uses discrete voice and gesture commands to select and interrupt predefined washing tasks~\cite{zlatintsi2020isupport}. Werner et al.~\cite{werner2020gesture} showed that 10--15 minutes of training improved older adults' gesture execution and the robot's command recognition. Continuous aiming requires the interface to convey both the direction and extent of an adjustment. Mapping palm displacement to showerhead yaw and pitch allows these adjustments to be made through a single continuous movement.

The interpretation of facial expressions varies across individuals and contexts~\cite{barrett2019expressions}. Accordingly, the proposed interface uses classifier outputs as supplementary control cues under a predefined policy. The facial expression module runs concurrently with hand tracking. When it issues a \texttt{STOP} request, the controller overrides the gesture-derived target and commands a preset side-facing orientation intended to redirect the spray away from the user. Gesture control resumes only after an explicit user action.
\section{DESIGN AND METHODOLOGY}

\begin{figure}[t]
    \centering
    \includegraphics[width=0.55\linewidth]{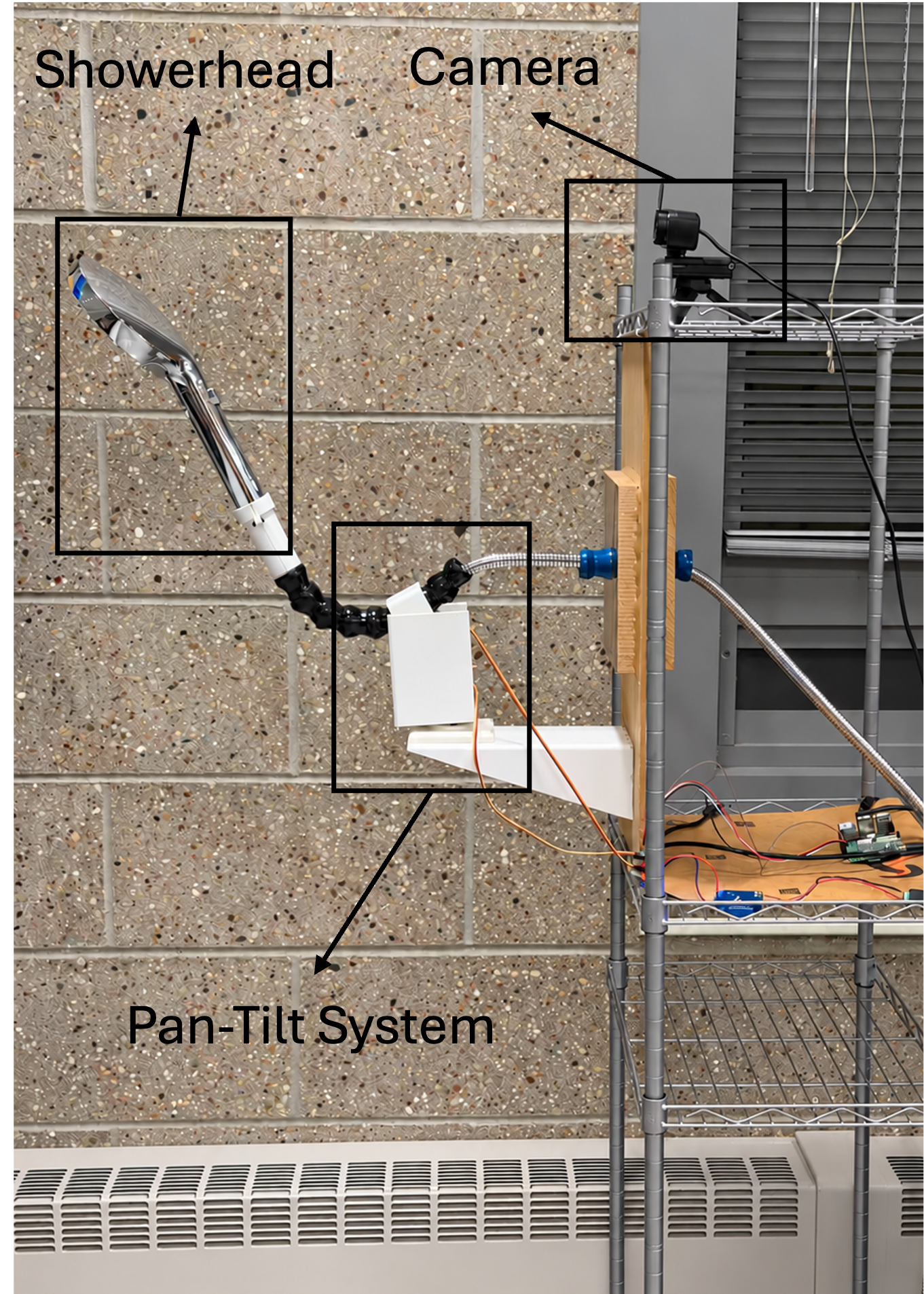}
    \caption{Assistive shower prototype comprising a showerhead, a two-axis pan--tilt mechanism, and a camera for visual interaction.}
    \label{fig:device_overview}
\end{figure}

The assistive shower prototype combines continuous gesture control with concurrent facial expression monitoring. Hand gestures control the orientation of a motorized two-axis pan--tilt mechanism, while facial expression monitoring provides a supplementary input to the supervisory controller.

\subsection{Device Design and System Architecture}
\label{sec:device_architecture}

The prototype consists of a showerhead mounted on a motorized two-axis pan--tilt mechanism, a supporting frame, and a user-facing camera (Fig.~\ref{fig:device_overview}). The mechanism uses two servo-driven rotational joints to adjust the showerhead orientation. The yaw joint rotates about the vertical axis to direct the showerhead horizontally, while the pitch joint rotates about a local horizontal axis to adjust its vertical orientation. These two rotations allow the showerhead to be aimed in different directions without manually repositioning it. The mechanism is attached to the supporting frame through a mounting bracket, and a flexible hose supplies water to the showerhead.

Images from the user-facing camera are processed concurrently by the hand tracking and facial expression modules. MediaPipe Hand Landmarker\cite{zhang2020mediapipe} tracks the user's palm, and the gesture mapping converts palm displacement into target yaw and pitch angles. Concurrently, a ResNet18 classifier continuously processes facial images to recognize expressions associated with predefined \texttt{STOP} conditions. The outputs of both modules are sent to a supervisory controller, which gives priority to \texttt{STOP} requests over gesture commands.

During active gesture control, palm movement updates the commanded yaw and pitch. A closed fist pauses gesture control and holds the last commanded angles. Loss of hand tracking also holds the last commanded angles. A \texttt{STOP} request takes priority in each of these conditions. The controller overrides the current target and commands the showerhead to a preset side-facing orientation intended to redirect the spray away from the user. Gesture control resumes only after an explicit open-palm gesture.

\subsection{Gesture-to-Pan--Tilt Mapping}
\label{sec:gesture_mapping}

When the supervisory controller accepts an open-palm gesture to activate or resume control, it records the current palm position and commanded yaw and pitch angles as references. The relative palm displacement is
\begin{equation}
\Delta x_k=x_k-x_0,
\quad
\Delta y_k=y_0-y_k.
\label{eq:palm_displacement}
\end{equation}
Here, $(x_k,y_k)$ is the tracked palm position at update $k$, and $(x_0,y_0)$ is the reference position. Coordinates are expressed in pixels, with $x$ increasing rightward and $y$ increasing downward. Thus, $\Delta x_k$ and $\Delta y_k$ are positive for rightward and upward palm motion, respectively.

The basic mapping from palm displacement to target angle is
\begin{equation}
\begin{aligned}
\theta_{y,k}^{*}
&=\theta_{y,0}+\frac{\Delta x_k}{\rho W}\theta_{y,\max},\
\theta_{p,k}^{*}=\theta_{p,0}+\frac{\Delta y_k}{\rho H}\theta_{p,\max},
\end{aligned}
\label{eq:palm_angle_mapping}
\end{equation}
where $\theta_{y,k}^{*}$ and $\theta_{p,k}^{*}$ are the target yaw and pitch angles, and $\theta_{y,0}$ and $\theta_{p,0}$ are their reference commands. The yaw and pitch limits are $\pm60^\circ$ and $\pm30^\circ$, respectively, with $\theta_{y,\max}=60^\circ$ and $\theta_{p,\max}=30^\circ$. The quantities $W$ and $H$ are the full image width and height in pixels. The dimensionless factor $\rho=0.20$ sets the image fraction used for normalization. A smaller $\rho$ yields a larger angular change for the same palm displacement.

A static deadzone suppresses small displacements around the reference position. The effective horizontal displacement is
\begin{equation}
\Delta x_k^{\mathrm{eff}}=
\begin{cases}
0, & |\Delta x_k|\leq d_x,\\[2pt]
\displaystyle
\frac{\Delta x_k-\operatorname{sgn}(\Delta x_k)d_x}{1-\delta_s},
& |\Delta x_k|>d_x.
\end{cases}
\label{eq:static_deadzone}
\end{equation}
Here, $\delta_s=0.08$ is the deadzone fraction, $d_x=\delta_s\rho W$ is the horizontal threshold in pixels, and $\operatorname{sgn}(\cdot)$ is the sign function. The denominator $1-\delta_s$ rescales the remaining displacement range. The same rule gives $\Delta y_k^{\mathrm{eff}}$ using $d_y=\delta_s\rho H$. The controller uses the effective displacements in Eq.~\eqref{eq:palm_angle_mapping}, clips the normalized ratios to $[-1,1]$ before adding the angular increments to the reference angles, and clips the resulting targets to the allowable yaw and pitch ranges.

A dynamic deadzone is proposed to suppress small fluctuations around the last accepted palm position. The horizontal update rule is
\begin{equation}
\bar{x}_k=
\begin{cases}
\bar{x}_{k-1}, & |x_k-\bar{x}_{k-1}|<d,\\
x_k, & |x_k-\bar{x}_{k-1}|\geq d.
\end{cases}
\label{eq:dynamic_deadzone}
\end{equation}
Here, $\bar{x}_k$ is the accepted horizontal palm position and $d$ is the update threshold in pixels. The same rule applies to $\bar{y}_k$, with $\bar{x}_0=x_0$ and $\bar{y}_0=y_0$. The proposed filter would substitute the accepted positions into Eq.~\eqref{eq:palm_displacement}, with $d=3$--$5~\mathrm{px}$ under consideration. The physical experiments used the static deadzone.

During active gesture control, the controller updates the position command for each servo toward the limited target angle according to
\begin{equation}
\theta_k=\theta_{k-1}+\alpha_k(\theta_k^*-\theta_{k-1}),
\quad
\alpha_k=1-e^{-\Delta t_k/\tau}.
\label{eq:angle_smoothing}
\end{equation}
For each axis, $\theta_k^*$ is the current limited target, $\theta_{k-1}$ is the previous position command, and $\theta_k$ is the smoothed position command sent to the corresponding servo. The smoothing weight $\alpha_k$ depends on the update interval $\Delta t_k$, which is capped at $0.10~\mathrm{s}$, and the time constant $\tau=0.12~\mathrm{s}$. The controller holds the last position command when gesture control is paused or hand tracking is lost.

\subsection{Pan--Tilt Kinematics and Spatial Positioning}
\label{sec:gimbal_kinematics}

The kinematic model assumes that the yaw and pitch axes intersect. Yaw is applied about the fixed $Z$ axis, followed by pitch about the rotated local $Y$ axis. The predicted position of the showerhead marker is
\begin{equation}
\mathbf{p}_s
=
\mathbf{p}_g
+
R_z(\theta_y)R_y(\theta_p)\mathbf{r}_0,
\label{eq:gimbal_fk}
\end{equation}
where $\mathbf{p}_g$ is the position of the assumed axis intersection and $\mathbf{r}_0$ is the marker offset from that intersection at zero yaw and pitch. The offset was set to $\mathbf{r}_0=[100,\,0,\,215]^{\mathsf T}~\mathrm{mm}$, corresponding to $100~\mathrm{mm}$ forward, zero lateral offset, and $215~\mathrm{mm}$ upward.

The yaw and pitch rotation matrices are
\begin{equation}
R_z(\theta_y)=
\begin{bmatrix}
\cos\theta_y & -\sin\theta_y & 0\\
\sin\theta_y & \cos\theta_y & 0\\
0 & 0 & 1
\end{bmatrix},
\
R_y(\theta_p)=
\begin{bmatrix}
\cos\theta_p & 0 & \sin\theta_p\\
0 & 1 & 0\\
-\sin\theta_p & 0 & \cos\theta_p
\end{bmatrix}.
\label{eq:gimbal_rotations}
\end{equation}
The model yaw angle $\theta_y$ has the same sign as the yaw command, whereas the model pitch angle $\theta_p$ has the opposite sign to the pitch command. 

For each gesture command, the kinematic model predicted the marker's start and end positions from the corresponding commanded yaw and pitch angles. Predicted and measured displacement magnitudes were computed as the Euclidean distances between their respective start and end positions. The absolute error was the absolute difference between these two displacement magnitudes.

\subsection{Deep Learning-Based Facial Expression Monitoring}
\label{sec:expression_monitoring}

An ImageNet-pretrained ResNet18 was adapted for seven-class facial expression recognition by replacing its final fully connected layer with a seven-output layer. The classes were Happy, Sad, Angry, Afraid, Disgusted, Surprised, and Neutral. RGB images were resized and padded before inference, and the class with the highest score was selected as the prediction.

The selected subset of the Karolinska Directed Emotional Faces (KDEF) dataset contains 980 frontal images from 70 subjects. A subject-independent split assigns 49 subjects (686 images) to training, 10 subjects (140 images) to validation, and 11 subjects (154 images) to testing. Images from both recording sessions of each subject are kept in the same subset so that the test subjects are distinct from the training and validation subjects.

During operation, the ResNet18 classifier continuously processes incoming facial images, and each classified expression is mapped to a binary control request according to
\begin{equation}
s=
\begin{cases}
\mathrm{CONTINUE}, & \hat{c}\in\{\mathrm{Happy},\mathrm{Neutral}\},\\
\mathrm{STOP}, & \text{otherwise}.
\end{cases}
\label{eq:expression_stop}
\end{equation}

Here, $\hat{c}$ denotes the predicted expression class, and $s$ denotes the resulting software request. Under the proposed policy, an image-processing failure also generates a \texttt{STOP} request. For offline evaluation, the same mapping is applied to the dataset's expression labels to obtain the reference request for each image.

In the proposed integrated controller, \texttt{STOP} requests take priority over gesture commands. Once triggered, the stopped state is maintained until the user explicitly resumes control. A subsequent \texttt{CONTINUE} request permits gesture control to continue when the controller is already active.
\section{RESULTS}

The physical prototype combined gesture-controlled aiming with facial expression monitoring on the same pan--tilt mechanism. During the hardware demonstration, a facial expression mapped to \texttt{STOP} overrode the gesture-derived target, and the motors turned the showerhead to a preset side-facing orientation. The quantitative evaluation compared measured and predicted showerhead displacements across 30 gesture commands and assessed expression recognition, request accuracy, and processing latency on images from held-out subjects.

\subsection{Gesture-Controlled Showerhead Motion}
\label{sec:gesture_motion_results}

\begin{figure}[t]
    \centering
    \includegraphics[width=0.48\textwidth]{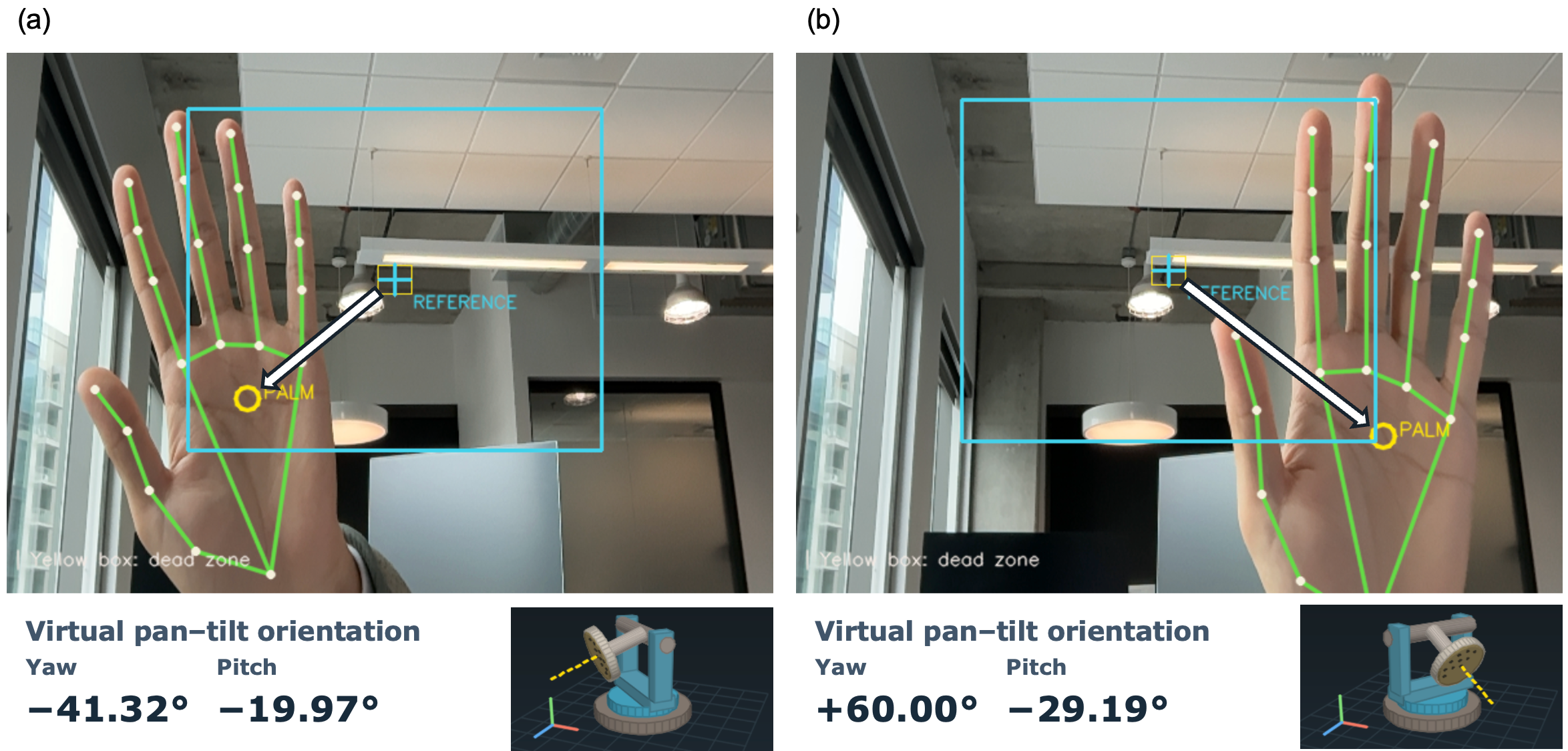}
    \caption{MediaPipe palm tracking and corresponding virtual pan--tilt orientations for (a) leftward and (b) rightward palm displacements. The arrows point from the reference position to the tracked palm center.}
    \label{fig:gesture_tracking}
\end{figure}

During gesture control, horizontal and vertical palm displacements relative to the reference position determine the yaw and pitch commands, respectively. In two representative examples, leftward and rightward palm displacements produced yaw commands of $-41.32^\circ$ and $+60.00^\circ$, respectively. The palm was below the reference position in both examples, yielding negative pitch commands. The corresponding virtual pan--tilt orientations are shown in Fig.~\ref{fig:gesture_tracking}.

\begin{figure*}[t]
    \centering
    \includegraphics[width=0.32\textwidth]{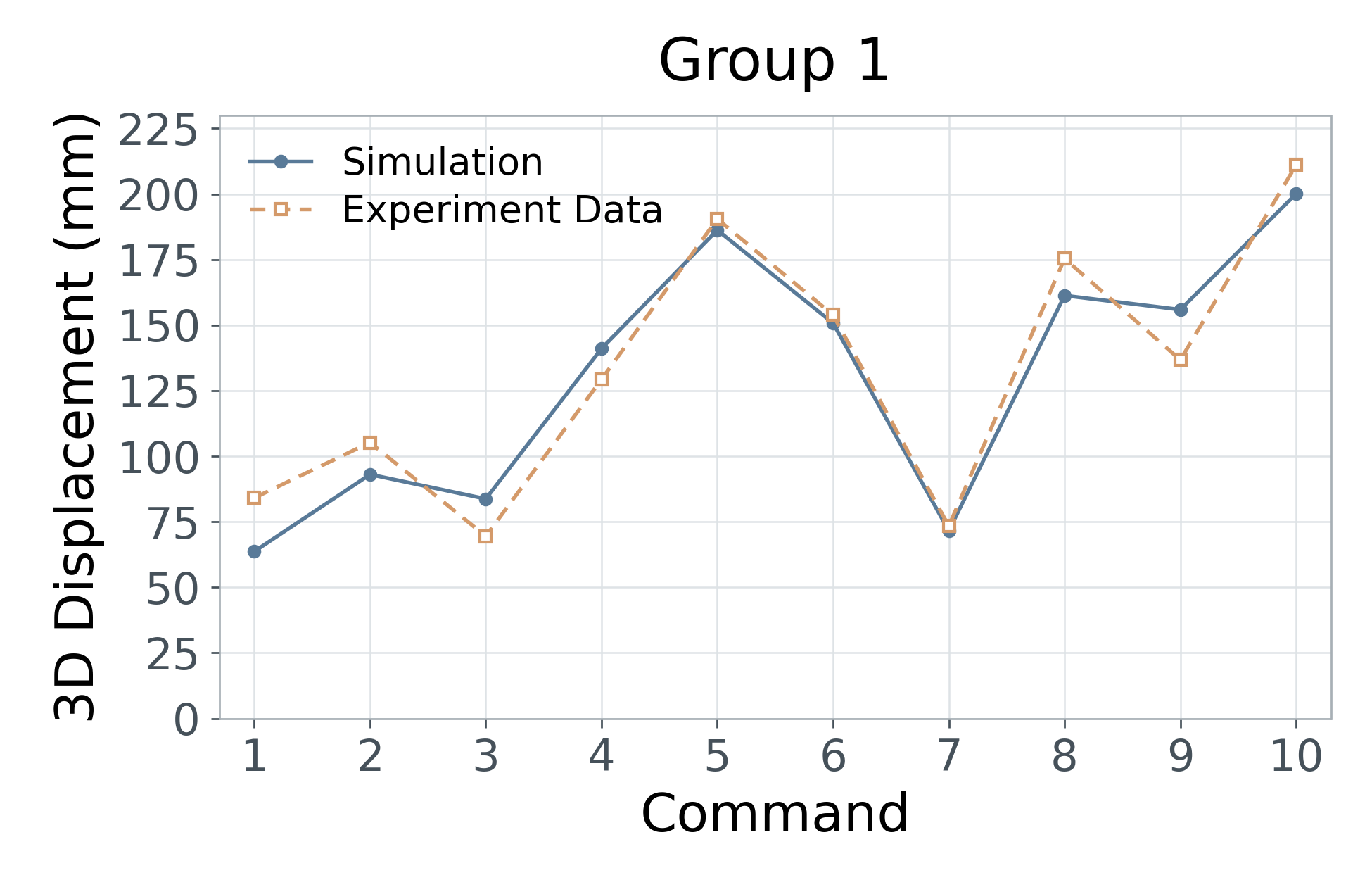}\hfill
    \includegraphics[width=0.32\textwidth]{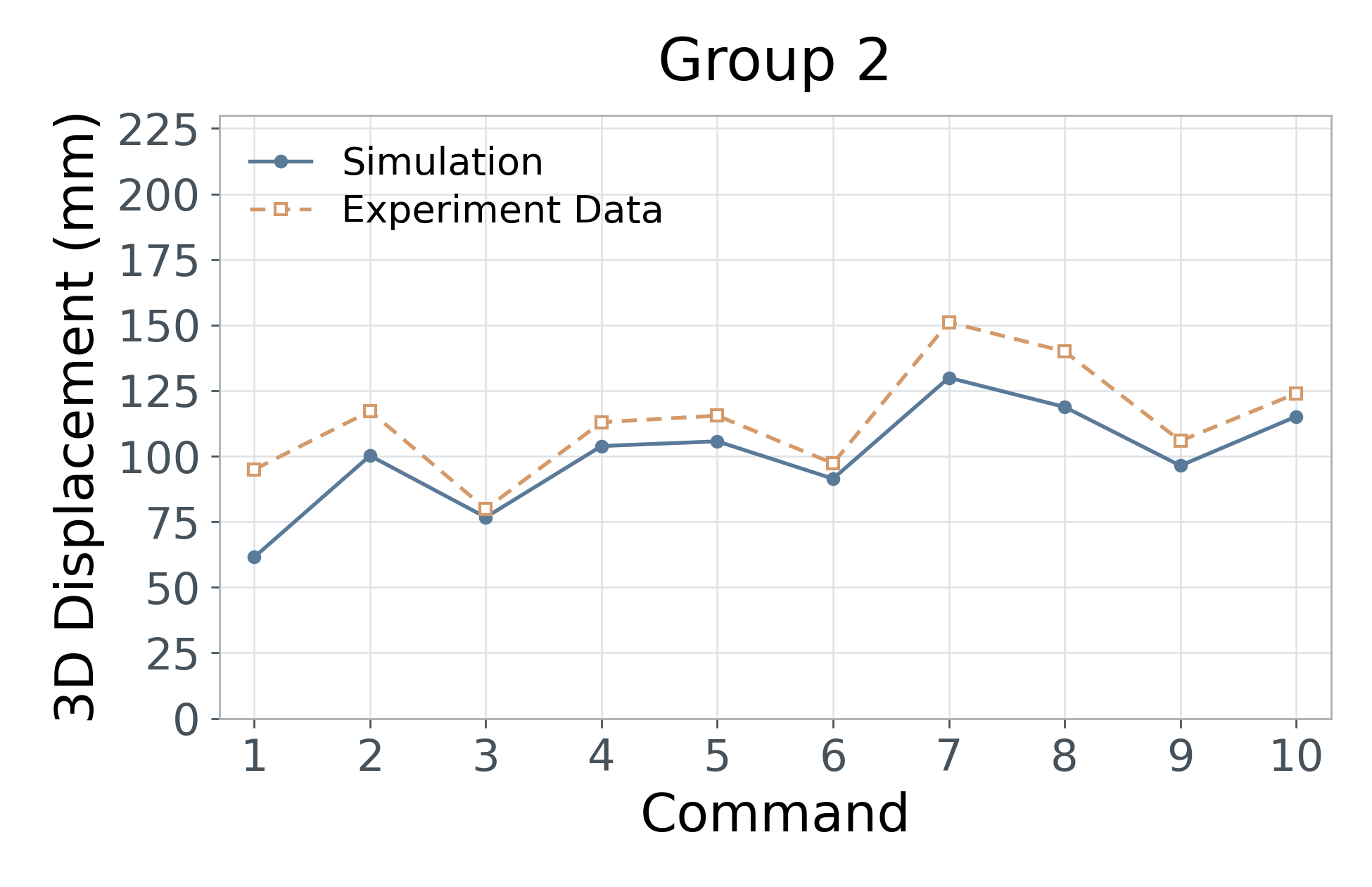}\hfill
    \includegraphics[width=0.32\textwidth]{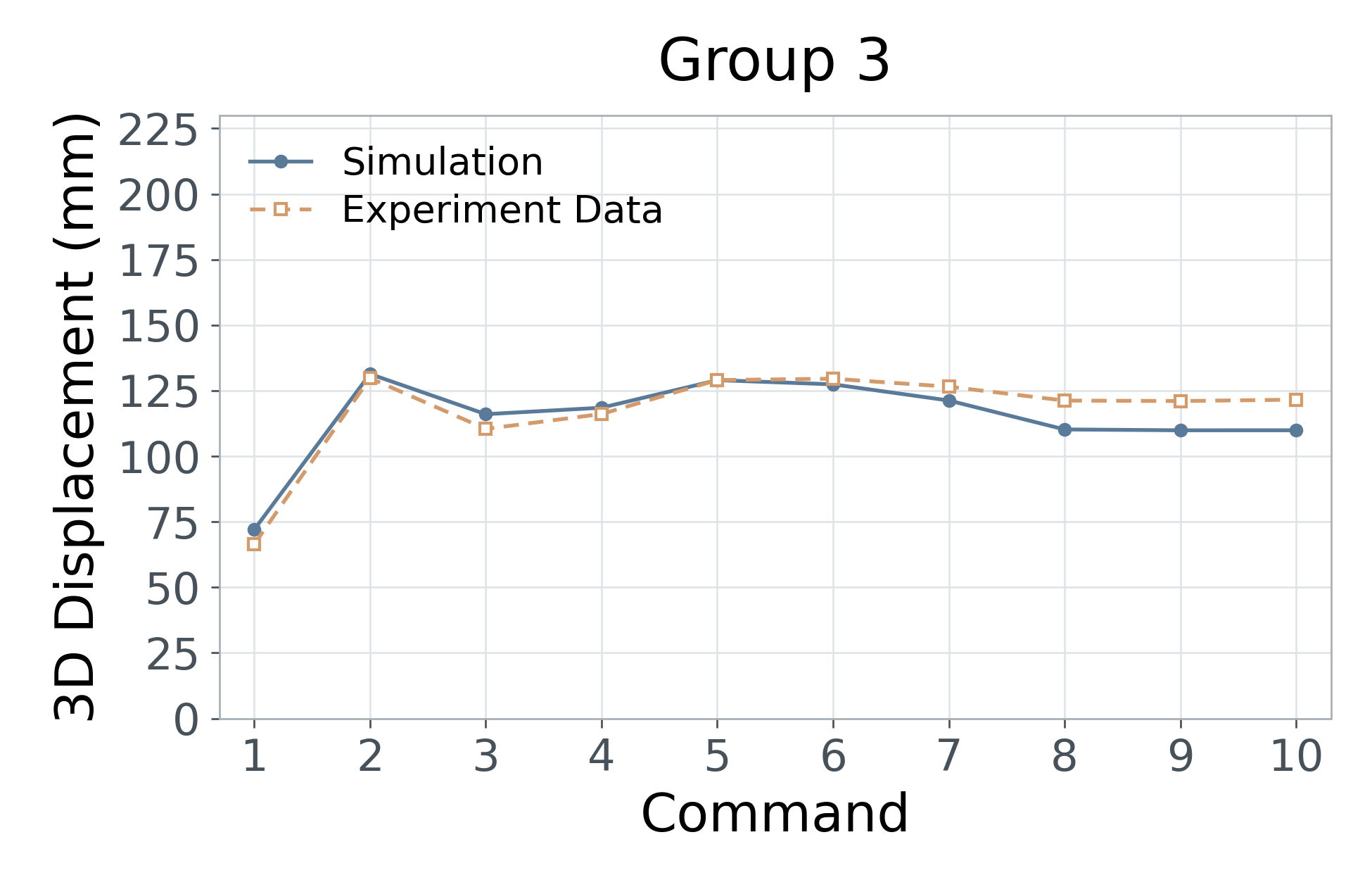}
    \caption{Predicted and measured showerhead marker displacement magnitudes for three groups of ten gesture commands. Groups~1, 2, and 3 are shown from left to right. Predictions were calculated from commanded yaw and pitch angles, and measurements were obtained with a RealSense depth camera.}
    \label{fig:gesture_displacement}
\end{figure*}

A RealSense depth camera tracked the three-dimensional position of a marker attached to the showerhead during three groups of ten gesture commands. The last valid marker observation for each motion served as the measured endpoint. The measured displacement magnitudes ranged from 66.47 to 211.03~mm and were compared with predictions from the pan--tilt kinematic model in Fig.~\ref{fig:gesture_displacement}.

Across all 30 commands, the mean absolute error (MAE) was 10.24~mm, the root-mean-square error (RMSE) was 12.65~mm, and the mean absolute percentage error (MAPE) was 9.04\%. The percentage errors were calculated relative to the measured displacement magnitude for each command. The MAEs for Groups~1, 2, and 3 were 11.20, 13.89, and 5.65~mm, respectively.

The predicted displacement was smaller than the measured displacement in 23 of the 30 trials. This difference may arise because the kinematic model calculates marker displacement using commanded servo angles and idealized mechanism geometry, whereas the RealSense camera measures the actual marker movement. Differences between the commanded and actual servo angles, as well as inaccuracies in the assumed rotation axes and marker position, may contribute to the observed errors.

\subsection{Facial Expression Recognition and Control Requests}

\begin{figure}[t]
    \centering
    \includegraphics[width=0.95\columnwidth]{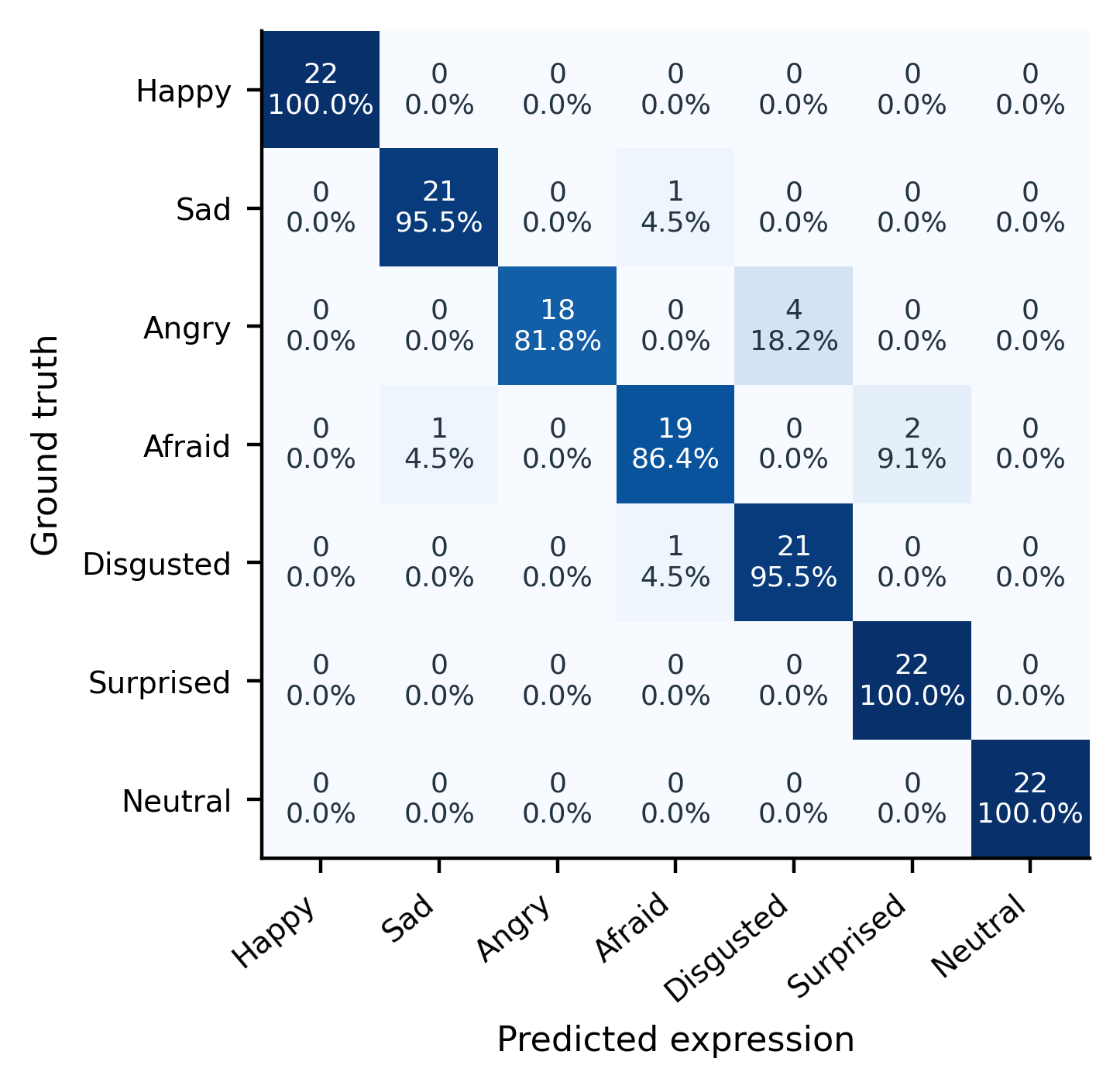}
    \caption{Seven-class facial expression confusion matrix for 154 test images from 11 held-out subjects. Rows indicate reference labels and columns indicate predictions. Each cell reports the sample count and row-normalized percentage.}
    \label{fig:expression_confusion}
\end{figure}

The ResNet18 classifier that supplied the override requests was evaluated offline on 154 frontal KDEF images from 11 subjects excluded from training and validation, with 22 images per expression class. It correctly classified 145 images, yielding an accuracy of 94.16\% and a macro-F1 score of 94.12\%. Recall was 100\% for Happy, Surprised, and Neutral, 95.45\% for Sad and Disgusted, 86.36\% for Afraid, and 81.82\% for Angry (Fig.~\ref{fig:expression_confusion}). The most frequent error was the classification of Angry as Disgusted, which occurred in four of the 22 Angry images.

\begin{figure}[t]
    \centering
    \includegraphics[width=\columnwidth]{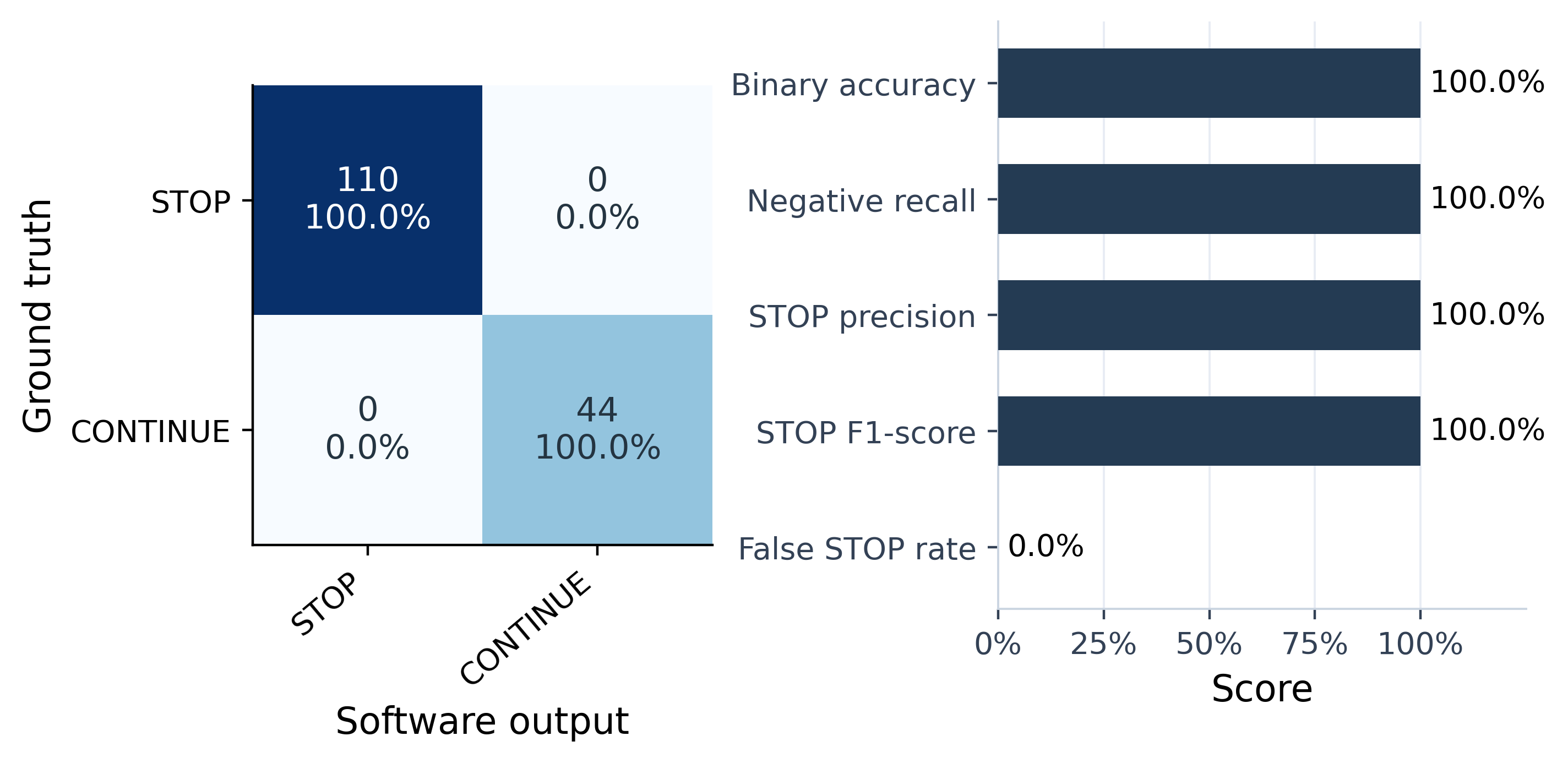}
    \caption{Offline evaluation of the predefined \texttt{STOP}/\texttt{CONTINUE} mapping. The binary confusion matrix is shown on the left and the performance metrics on the right.}
    \label{fig:binary_performance}
\end{figure}

All nine classification errors occurred between expression classes mapped to the same \texttt{STOP} request. The resulting requests matched the reference requests for all 154 images, including 110 \texttt{STOP} and 44 \texttt{CONTINUE} samples (Fig.~\ref{fig:binary_performance}). Binary accuracy and \texttt{STOP} precision, recall, and F1-score were all 100\% on this test set of posed expressions. In every hardware trial, the facial-expression-triggered \texttt{STOP} request overrode gesture control, and the showerhead turned to the preset side-facing orientation and stopped there.

\begin{figure}[t]
    \centering
    \includegraphics[width=0.95\columnwidth]{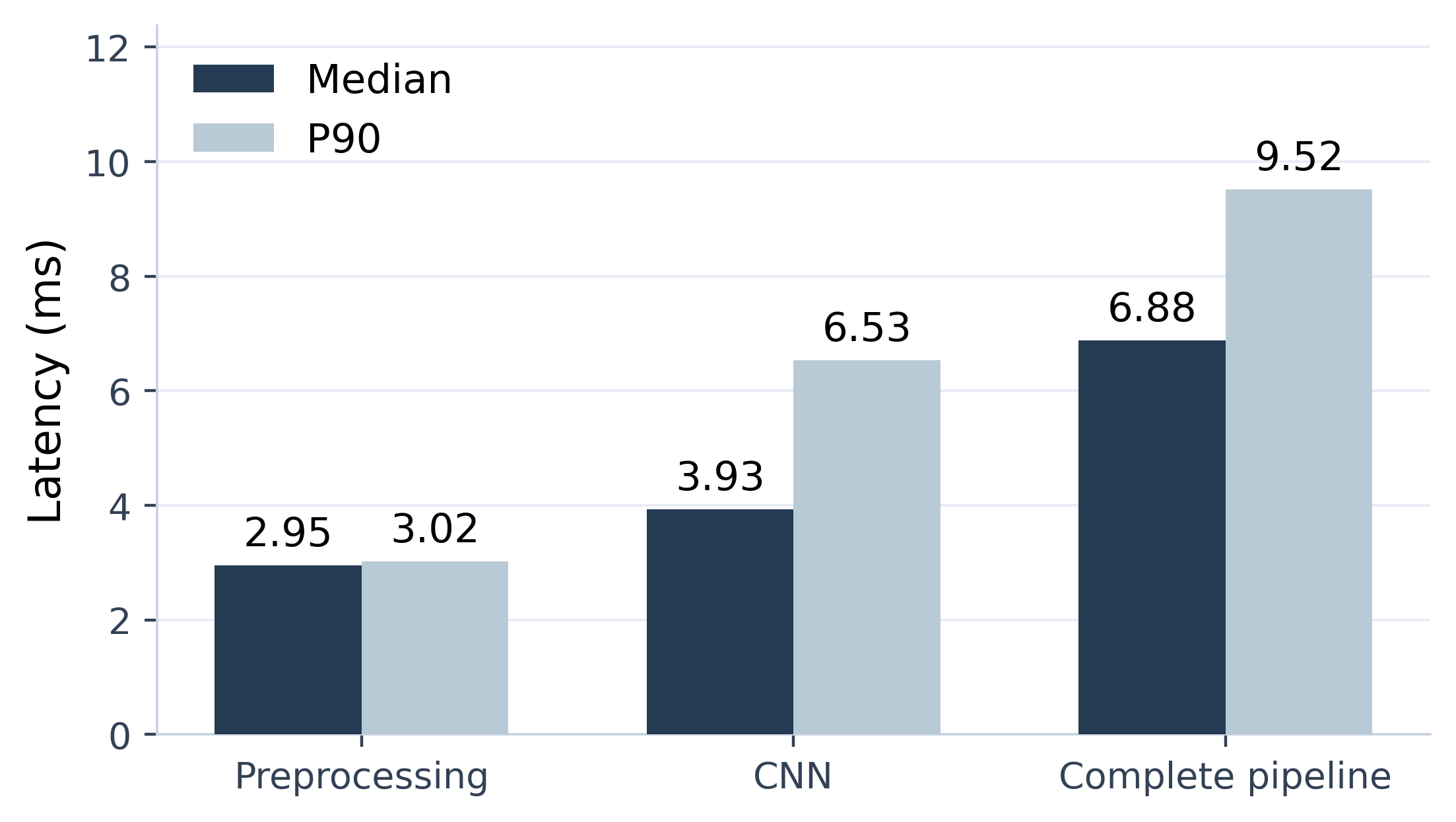}
    \caption{Median and 90th-percentile (P90) processing latency across 770 offline evaluations using the MPS backend. Image-to-request latency includes preprocessing, ResNet18 inference, and expression-to-request mapping.}
    \label{fig:processing_latency}
\end{figure}

Image-to-request latency was measured offline on a MacBook Air with an Apple M4 chip using the Metal Performance Shaders (MPS) backend. After warmup, five passes through the 154 preloaded test images yielded 770 timed evaluations. Once a facial image was available to the expression module, the median time to generate a \texttt{STOP} or \texttt{CONTINUE} request was 6.88~ms, with a 90th-percentile latency of 9.52~ms (Fig.~\ref{fig:processing_latency}). Median preprocessing and ResNet18 inference times were 2.95~ms and 3.93~ms, respectively.

\section{CONCLUSIONS AND FUTURE WORK}

This study developed an assistive shower prototype that combines gesture-controlled aiming and facial expression recognition on a single motorized pan--tilt mechanism. Across 30 gesture commands, the mean absolute difference between predicted and measured showerhead marker displacement magnitudes was 10.24~mm. In every hardware trial, a facial-expression-triggered \texttt{STOP} request overrode gesture control, and the showerhead turned to the preset side-facing orientation and stopped there. In the offline evaluation, the ResNet18 classifier achieved 94.16\% accuracy on 154 facial images from 11 held-out subjects. All test images produced the expected \texttt{STOP} or \texttt{CONTINUE} request, with a median image-to-request latency of 6.88~ms on an Apple M4 chip.

Future work will investigate a compliant soft robotic arm that repositions and reorients the showerhead to reach different body regions and accommodate different user postures. The arm's compliance is intended to reduce forces during unintended contact. User studies with older adults and individuals with limited mobility will assess their ability to aim the showerhead toward intended body regions using hand gestures, as well as ease of control, comfort, and perceived safety during representative showering tasks.

\bibliographystyle{asmems4}

\begin{acknowledgment}
This project was developed under a grant from the National Institute on Disability, Independent Living, and Rehabilitation Research (NIDILRR; 90REGE0021) under the auspices of the Rehabilitation and Engineering Research Center on Technologies to Support Aging Among People with Long-Term Disabilities (TechSAge; www.TechSAgeRERC.org). NIDILRR is a Center within the Administration for Community Living (ACL), Department of Health and Human Services (HHS). The authors would like to acknowledge the design suggestions from Prof.Ian M Rice and Prof.Wendy A Rogers from the College of Applied Health at the University of Illinois.
\end{acknowledgment}

\bibliography{Reference}

\end{document}